\pdfoutput=1
\documentclass[conference]{IEEEtran}
\IEEEoverridecommandlockouts
\usepackage[T1]{fontenc} 
\usepackage{cite}
\usepackage{amsmath,amssymb,amsfonts}
\usepackage{graphicx}
\usepackage{textcomp}
\usepackage{xcolor}
\usepackage{colortbl}
\usepackage{booktabs}
\usepackage{multirow}
\usepackage{array}
\usepackage{url}
\usepackage{eso-pic}

\definecolor{wA}{HTML}{C6EFCE} 
\definecolor{wB}{HTML}{E2F0D9} 
\definecolor{wC}{HTML}{FFF2CC} 
\definecolor{wD}{HTML}{FCE4D6} 
\definecolor{wE}{HTML}{F8CBAD} 

\def\BibTeX{{\rm B\kern-.05em{\sc i\kern-.025em b}\kern-.08em
    T\kern-.1667em\lower.7ex\hbox{E}\kern-.125emX}}
\newcommand{\NA}{\textit{n/a}}

\begin{document}

\title{AthenaTTS-Bench: Evaluation Framework for Complex Linguistic Challenges in Modern Greek}

\author{
\IEEEauthorblockN{Georgios Syllas, Kosmas Kritsis,
Georgios Paraskevopoulos, Vassilis Katsouros}
\IEEEauthorblockA{
Institute for Language and Speech Processing, Athena R.C., Greece\\
\texttt{\{georgios.syllas,kosmas.kritsis,g.paraskevopoulos,vsk\}@athenarc.gr}
}
}

\maketitle

\AddToShipoutPictureBG*{%
  \AtPageUpperLeft{%
    \put(0,\LenToUnit{-0.42in}){%
      \makebox[\paperwidth]{%
        \parbox[t]{\textwidth}{\centering\scriptsize
          Accepted and presented at the 2026 IEEE Spoken Language Technology Workshop (SLT 2026).%
        }%
      }%
    }%
  }%
  \AtPageLowerLeft{%
    \put(0,\LenToUnit{0.30in}){%
      \makebox[\paperwidth]{%
        \parbox[b]{\textwidth}{\centering\scriptsize
          \textcopyright~2026 IEEE. Personal use of this material is permitted. Permission from IEEE must be obtained for all other uses, in any current or future media, including reprinting/republishing this material for advertising or promotional purposes, creating new collective works, for resale or redistribution to servers or lists, or reuse of any copyrighted component of this work in other works.%
        }%
      }%
    }%
  }%
}

\begin{abstract}
Text-to-speech (TTS) quality is high for high-resource languages, but evaluation
infrastructure remains scarce elsewhere. We introduce AthenaTTS-Bench, a
stratified benchmark and evaluation framework for Modern Greek, targeting
phenomena that challenge TTS: gender-agreeing numeral expansion, acronym
reading-style ambiguity, abbreviations, punctuation, and Greek-English
code-switching. We evaluate eight open-weight systems from four model families
(VITS, Chatterbox, Parler-TTS, and MMS-TTS), spanning from-scratch training,
Greek fine-tuning, and zero-shot use, under three text-normalization conditions
(raw, deterministic rules, and a self-hosted Greek large language model). The
benchmark comprises 5,040 clips; a held-out validation set pairs
training-excluded natural recordings from two training speakers with matched
syntheses. The framework combines normalization-aware word/character error
rates, an offline stack (WhisperX, UTMOS, ECAPA speaker similarity), an LLM
audio judge, and a 30-listener human study assessing how each metric aligns with
listener mean opinion scores. Text normalization substantially reduces word
error rate, with deterministic rules capturing most of the gain. Code-switching
is hardest, and the phenomena fall into a needs-nothing, needs-rules, or
needs-context taxonomy. We release the benchmark, evaluation code, prompts, and per-clip outputs
to support similar evaluations in other under-served languages.
\end{abstract}

\begin{IEEEkeywords}
speech synthesis evaluation, text normalization, Greek, lower-resourced
languages, MOS prediction, LLM-as-a-judge
\end{IEEEkeywords}

\section{Introduction}
Neural text-to-speech (TTS) now approaches human quality for high-resource
languages, yet its \emph{evaluation} infrastructure, including shared test sets,
listening-test protocols, and trained quality predictors, remains concentrated
in those languages. For most others, a practitioner cannot answer a basic
deployment question: \emph{which} system should I use, and \emph{where} will it
fail? Multilingual data has grown mainly on the recognition side (e.g., Common
Voice~\cite{commonvoice}, FLEURS~\cite{fleurs}); comparable synthesis-evaluation
resources remain rare.

\textbf{Paradigms in TTS evaluation.} The scarcity is methodological as well as
material. The Blizzard Challenge established corpus-level human listening
tests, but mean opinion score (MOS) is sensitive to listener pools,
instructions, and protocol
details~\cite{wester2015listeners,chiang2023details,cooper2024review}, and
aggregate MOS obscures localized failures~\cite{wagner2019speech}. We therefore
adopt multi-dimensional diagnostic evaluation and port CheckList-style
behavioral testing~\cite{ribeiro2020checklist} from NLP to speech synthesis.

\textbf{Front-end text normalization.} Many such localized failures originate
before synthesis, in the text front end. Classical front ends are rule- or
finite-state-transducer based~\cite{ebden2015kestrel}: deterministic, but weak at
context-dependent disambiguation such as acronym reading style or heteronyms.
Neural sequence-to-sequence normalizers broaden coverage but risk unrecoverable,
hallucinated errors~\cite{sproat2016rnntn,zhang2019neuraltn}, especially where
local rules fail in heavily inflected languages. We instead make normalization
an \emph{experimental factor}, contrasting deterministic Greek rules with a
context-aware LLM on phenomena such as gender-agreeing numerals.

\textbf{Automatic quality estimation and LLM judges.} Diagnosing systems at
benchmark scale also requires automatic scores. Non-intrusive predictors
such as UTMOS~\cite{saeki2022utmos}, the VoiceMOS-2022 Challenge
winner~\cite{huang2022voicemos}, rate waveform naturalness but are trained
predominantly on English ratings (e.g.\ SOMOS~\cite{maniati2022somos}) and can be
brittle cross-lingually, so we use them only for relative comparison. LLM
judging is established for text~\cite{zheng2023judge}, and audio models such
as SALMONN~\cite{tang2023salmonn} and Qwen-Audio~\cite{chu2023qwen} extend it to
speech; we use a reference-aware audio-LLM judge~\cite{gemini2025} as one of four
signals, alongside offline WhisperX WER/CER~\cite{bain2023whisperx} and ECAPA-TDNN
speaker similarity~\cite{desplanques2020ecapa}, and validate rather than treat it
as ground truth.

Greek illustrates these gaps concretely: despite roughly 13.5\,million speakers
and official European Union status, it has no public TTS benchmark or Greek MOS corpus. Greek is also absent from
widely used multilingual zero-shot systems~\cite{casanova2024xtts}, and is
reached mainly through massively multilingual models~\cite{pratap2024mms}.
Language-specific phenomena compound the problem: gender-agreeing numeral
expansion (\emph{tris anthropoi} ``three people'' vs.\ \emph{tria vivlia}
``three books''), acronym reading-style ambiguity (letter-by-letter
$\mathit{OHE}$, word-like $\mathit{NATO}$, expanded $\mathit{ELSTAT}$), and
pervasive Greek-English code-switching have no standard normalization test set.

\textbf{Greek and lower-resourced speech.} Nor does prior Greek work fill the
gap: Greek TTS dates back over two decades~\cite{xydas2001text}, and recognition
and NLP resources have since
matured~\cite{digalakis2003greek,paraskevopoulos2024m2ds2,paraskevopoulos2024greekpodcasts,vakirtzian2024dialects},
alongside open Greek LLMs~\cite{roussis2025krikri,voukoutis2024meltemi}, but
synthesis evaluation has not kept pace, and no standardized benchmark covers
Greek-specific complexities such as morphological stress shifts and
code-switching.

We address this with AthenaTTS-Bench, the first standardized TTS benchmark for
Greek, asking four research questions: which Greek text phenomena most degrade
synthesis (\textbf{RQ1}); whether text preprocessing improves intelligibility
(\textbf{RQ2}); when deterministic rules suffice and when context-aware LLM
normalization adds value (\textbf{RQ3}); and whether model families fail
differently (\textbf{RQ4}).

\noindent\textbf{Contributions.} AthenaTTS-Bench provides:
\emph{(C1)}~a phenomenon-stratified Greek TTS benchmark with 140
provenance-tracked Wikipedia sentences (20 in each of seven scenarios),
three normalization conditions, and 12 system-voices, yielding
$140\times3\times12=5{,}040$ clips, 
\emph{(C2)}~an evaluation stack combining offline normalization-aware
WER/CER through WhisperX~\cite{bain2023whisperx,radford2023whisper},
UTMOS~\cite{saeki2022utmos}, and ECAPA speaker
similarity~\cite{desplanques2020ecapa} with a reference-aware audio-LLM judge 
and \emph{(C3)}~a 560-clip held-out validation set anchoring a
30-listener study on natural recordings and matched syntheses, used to
correlate automatic metrics with listener judgments.
Section~\ref{sec:benchmark} specifies the complete protocol.

\section{Methodology}
\label{sec:dev}
We evaluate eight systems from four model families, trained from scratch,
fine-tuned, or used off the shelf with public and proprietary Greek
corpora. Training and fine-tuning used a single A100-class GPU node,
without normalization beyond that already present in the corpora
(Sec.~\ref{sec:data}).

\subsection{Training data}
\label{sec:data}
We draw on a mix of public and proprietary Greek speech. Two corpora are public:
Common Voice~\cite{commonvoice} (Greek, a cleaned subset of 14{,}312 multi-speaker
utterances, $\sim$17\,h, with speaker identifiers) and
CSS10~\cite{park2019css10} (Greek, 1{,}843 single-speaker audiobook utterances, $\sim$4\,h).
Three further single-speaker corpora are proprietary and \emph{cannot be
released}. Two are large
single-speaker news-reading corpora, a
male voice (12{,}220 segments, 38.9\,h, from four Greek outlets) and a female
voice (10{,}120 segments, 37.8\,h, from five outlets), both delivered at
44.1\,kHz; the third is a smaller 3.5\,h male set (2{,}570 segments at
44.1\,kHz). All three have human-verified transcriptions. Before training, we
reserved a small, disjoint set of recordings from the two news speakers for
validation (Sec.~\ref{sec:bench}), absent from every training and fine-tuning
set used below. For each
model, inputs were resampled to its target rate and underwent light silence
trimming and quality screening before training. These proprietary training corpora are not part of the
phenomenon-stratified AthenaTTS-Bench test set. New Greek TTS systems
can be evaluated on the benchmark without access to these corpora.

Every training transcript is normalized, verbalized Greek: in
the news corpora the transcribers spelled out numbers, dates, units, and
abbreviations as Greek words, and the public corpora ship normalized
transcriptions. The systems are
thus trained almost exclusively on Greek orthography, with no digits, no
glyph-form acronyms, and essentially no Latin-script or English tokens. At
inference the models expect normalized input, which (Sec.~\ref{sec:results})
makes raw text out-of-distribution and code-switching, unseen in training, the
hardest scenario.

\subsection{TTS systems and fine-tuning}
\label{sec:systems}
\textbf{VITS and MMS-TTS.} VITS~\cite{kim2021vits} is an end-to-end
VAE-with-flows model, and the multilingual MMS-TTS~\cite{pratap2024mms} is a
per-language VITS variant; we evaluate both. We train a multi-speaker Greek VITS
from scratch for 300 epochs on \emph{all} the Sec.~\ref{sec:data} data (Common
Voice, CSS10, and the three proprietary corpora), at 22.05\,kHz, rendering its two
news-corpus voices, one female and one male. We also fine-tune the Greek MMS-TTS
checkpoint (\texttt{facebook/mms-tts-ell}) into two single-speaker voices (50
epochs each) on the 38.9\,h male and 37.8\,h female news corpora, at 16\,kHz.

\textbf{Chatterbox (off-the-shelf and LoRA).} The Chatterbox multilingual
model~\cite{resemble2025chatterbox} is used in two forms. The stock base is run zero-shot (no
fine-tuning) with a female and a male reference clip. We also adapt it to Greek
with LoRA on the T3 backbone only (full fine-tuning performed worse), for three
epochs on the two $\sim$40\,h single-speaker news corpora; the female and male
reference clips are taken from those two speakers, so the base and LoRA systems
differ only in the adaptation. Synthesis is at 24\,kHz.

\textbf{Parler-TTS.} Parler-TTS~\cite{lyth2024parler}
is an autoregressive transformer that generates discrete audio-codec tokens from
the input transcript together with a free-form natural-language \emph{description}
of the target voice and recording conditions. From the multilingual Parler-TTS
Mini~v2 checkpoint we train two
multi-speaker Greek systems for 200 epochs on all of the data in
Sec.~\ref{sec:data}, at 44.1\,kHz. The two see identical audio and differ
\emph{only} in the style of the conditioning description, a contrast introduced in
prior work~\cite{syllas2026deterministicpromptingspeakerstablelowresource}: \emph{det} uses deterministic comma-separated
attribute strings, and \emph{llm} uses natural-language sentences. Each is
rendered with a female and a male voice, so the two appear as the dual-voice
systems \texttt{par\_det} and \texttt{par\_llm}. Finally, \texttt{par\_greek\_male} is an
independently developed male Parler-TTS fine-tune, trained on CSS10, Common Voice,
and the 3.5\,h male set and then fine-tuned on the 3.5\,h male set. We include it
as an external comparison point; its training recipe is in prior work~\cite{syllas2026deterministicpromptingspeakerstablelowresource}. Synthesis sampling rates follow the respective checkpoint/corpus
configurations: 16\,kHz for MMS-TTS, 22.05\,kHz for VITS, 24\,kHz for
Chatterbox, and 44.1\,kHz for Parler-TTS.

\section{The AthenaTTS-Bench Evaluation Protocol}
\label{sec:benchmark}
We define the phenomenon-stratified benchmark, then the automatic scoring stack
and the held-out human study that validates the metrics against listener
judgments.

\subsection{Phenomenon-stratified dataset}
\label{sec:bench}
\textbf{Texts and provenance.} The benchmark is curated from Wikipedia across
seven topic domains; every sentence carries its \texttt{source\_url}, a word
count, and phenomenon flags, validated by continuous-integration scripts. The reported benchmark uses the seven scenarios
in Table~\ref{tab:scenarios}, with twenty seeded sentences per scenario
($\leq 25$ tokens $\approx 10$\,s), giving 140 sentences. The seven scenarios are
\texttt{normal\_text} (baseline prosody and phoneme coverage),
\texttt{morphological} (clitics, compounds, stress shift), \texttt{acronyms}
(letter-by-letter vs.\ word vs.\ expanded), \texttt{numbers\_dates} (numeral
gender, date/currency expansion), \texttt{punctuation} (pausing cues),
\texttt{abbreviations} (e.g.\ \emph{k.lp.}, \emph{p.X.}), and \texttt{codeswitching}
(Greek-English transitions).
These choices target two documented failure sources. First, written-to-spoken
conversion in TTS is dominated by non-standard words such as numbers, dates,
abbreviations, and acronyms, often requiring language-specific grammars and
context-sensitive verbalization~\cite{ebden2015kestrel,wu2016writtenspoken,ro2022transformertn}.
Second, code-switching is common in multilingual communities yet resource-scarce,
and code-switching TTS is known to stress naturalness, consistency, and prosody
stability~\cite{sitaram2019codeswitch,qiang2022codeswitchtts}.
Each sentence is rendered under three normalization conditions by the twelve
benchmark system-voices, giving 5,040 clips; the multi-speaker VITS counts as a
single system-voice whose clips are split between its female and male speakers
and reported per speaker (Table~\ref{tab:systems-metrics}). Because the selection is
seeded and identical across conditions, every condition comparison is
\emph{paired} at the sentence level.

\textbf{Normalization conditions} (independent variable).
\emph{raw} uses text exactly as curated, probing each system's built-in
front end. \emph{regex} uses a unit-tested deterministic Greek
normalizer covering gender-agreeing cardinals/ordinals, dates, times,
percentages, currencies, decimals/fractions, and phone numbers. It also
covers $\sim$50 acronym and $\sim$30 abbreviation entries, but does not
handle case inflection or contextual acronym disambiguation. Its rules
were drafted by a frontier LLM (Gemini~3.5~Flash~\cite{gemini2025}) from
a Greek normalization specification, then unit-tested and frozen. The
resulting front end is deterministic and offline at evaluation time.
\emph{llm} uses a self-hosted Greek-adapted 8B
LLM~\cite{roussis2025krikri} with greedy decoding and a detailed Greek
system prompt. Output guards clean the response and validate empty,
refusal, and length cases, falling back to the original text with a
per-sentence audit. The three conditions form a graded factor
(\emph{none}, \emph{rules}, \emph{context}), allowing each phenomenon to
be classified by the cheapest treatment.

\textbf{Held-out natural-speech validation set.} Separately, 80 gender-balanced
sentences held out from training (Sec.~\ref{sec:data}) are synthesized once
(\emph{raw} only). Each sentence has seven applicable system outputs; the female
and male MMS fine-tunes apply only to their respective halves, yielding 560 clips
across all eight model-level systems. Each clip is paired with the matching
\emph{natural} recording from one of the two long-form speakers (one female, one
male). Natural and synthetic clips receive the \emph{identical} automatic stack.
This set is not a second difficulty benchmark but the basis for the human study
(Sec.~\ref{sec:human}), which applies the automatic metrics and listener MOS to
the same clips.

\begin{table}[t]
\caption{AthenaTTS-Bench scenarios (20 sentences each): WER by normalization and
pooled over conditions (\emph{overall}), plus the cheapest effective treatment
(\emph{Verdict}).}
\label{tab:scenarios}
\centering
\footnotesize
\setlength{\tabcolsep}{4pt}
\begin{tabular}{@{}lcccc l@{}}
\hline
Scenario & raw & regex & llm & overall & Verdict\\
\hline
\texttt{normal\_text}   & \cellcolor{wA}0.090 & \cellcolor{wA}0.087 & \cellcolor{wA}0.104 & \cellcolor{wA}0.094 & none\\
\texttt{morphological}  & \cellcolor{wA}0.104 & \cellcolor{wA}0.115 & \cellcolor{wB}0.141 & \cellcolor{wB}0.120 & none\\
\texttt{acronyms}       & \cellcolor{wC}0.276 & \cellcolor{wB}0.162 & \cellcolor{wB}0.138 & \cellcolor{wB}0.192 & rules(+llm)\\
\texttt{numbers\_dates} & \cellcolor{wD}0.349 & \cellcolor{wA}0.087 & \cellcolor{wB}0.145 & \cellcolor{wB}0.194 & rules\\
\texttt{punctuation}    & \cellcolor{wC}0.238 & \cellcolor{wB}0.158 & \cellcolor{wC}0.201 & \cellcolor{wB}0.199 & rules\\
\texttt{abbreviations}  & \cellcolor{wD}0.377 & \cellcolor{wB}0.152 & \cellcolor{wB}0.127 & \cellcolor{wC}0.219 & rules(+llm)\\
\texttt{codeswitching}  & \cellcolor{wE}0.473 & \cellcolor{wD}0.450 & \cellcolor{wD}0.359 & \cellcolor{wD}\textbf{0.428} & context\\
\hline
\textit{mean}           & \cellcolor{wC}0.273 & \cellcolor{wB}0.173 & \cellcolor{wB}0.173 & \cellcolor{wC}0.207 & \\
\hline
\end{tabular}
\end{table}

\subsection{Evaluation protocol}
\label{sec:method}
Four automatic tracks score each clip. WER/CER, UTMOS, and speaker similarity
run fully offline on a single GPU node; the audio-LLM judge is an additional
frontier-model proxy with independent failure modes.
Before any scoring, an audio quality-control gate verifies existence, duration
bounds, per-system sample-rate consistency, near-silence, and clipping.

\textbf{Intelligibility (WER/CER).}
Synthesized audio is back-transcribed with WhisperX
(\texttt{large-v3}, \texttt{language=el}, alignment off)~\cite{bain2023whisperx,radford2023whisper}
and compared to the text the system was asked to read~\cite{morris2004wer}.
To score what was \emph{spoken} rather than its written form, we verbalize
the reference and the ASR hypothesis identically before alignment: digits, dates,
times, percentages, currencies, and dictionary abbreviations are spelled out as
Greek words, accents are folded, and final sigma is unified. Crucially we do
\emph{not} equate an acronym with its expansion, since spelling out a letter
sequence and saying the full name are genuinely different spoken outcomes. This
makes the raw and normalized conditions directly comparable.

\textbf{UTMOS.} The VoiceMOS-2022 Challenge~\cite{huang2022voicemos} winner \texttt{utmos22\_strong}~\cite{saeki2022utmos}
predicts a 1-5 naturalness score from the waveform alone, so
it fails independently of the WER track. It is English-trained (BVCC), hence
used only for \emph{relative} comparison.
\textbf{Speaker similarity.} ECAPA-TDNN embeddings~\cite{desplanques2020ecapa}
give the cosine similarity of each clip to its system's target-voice reference
WAV (assigned by gender), a relative voice-preservation signal rather than an
identity claim.

\textbf{Audio-LLM judge.} A reference-aware frontier multimodal
model~\cite{gemini2025} (\texttt{gemini-3.5-flash}, temperature~0, strict JSON,
flaw-first prompt) rates overall quality plus naturalness and intelligibility on
1-5. Unlike the three offline tracks, this judge is a cloud model; we report it
as a proxy with its own biases, validated against the offline signals in
Sec.~\ref{sec:res-judge}, never as a replacement for human ratings. We note that
offline open audio-LLMs (Qwen2.5-Omni and Qwen3-Omni) were non-discriminative in
piloting, motivating the frontier judge.

\textbf{Statistics.} We report means for system$\times$scenario$\times$method
cells. System rankings on the judge score use sentence-paired
\emph{Wilcoxon signed-rank}~\cite{wilcoxon1945} tests with
\emph{Holm}~\cite{holm1979} correction, and validity is summarized with
Pearson/Spearman correlations at the system or condition level.

\subsection{Human study}
\label{sec:human}
We report a human listening study with 30 native-Greek listeners on the held-out
natural-speech validation set, covering naturalness, intelligibility, and speaker
similarity; it provides the listener reference against which the automatic
metrics are validated (Sec.~\ref{sec:res-judge}).

\textbf{Design.} The study covers ten conditions: the four Chatterbox voices, the four description-conditioned
Parler voices, and the multi-speaker VITS rendered per speaker as a female and a
male condition. The independent fine-tune (\texttt{par\_greek\_male}) and the
two MMS single-speaker fine-tunes are omitted to keep sessions short. The natural
recordings are added as a \texttt{ground\_truth} topline, for eleven conditions in
total. \emph{Part A (naturalness, intelligibility)} comprises 450 single-clip
stimuli (370 synthetic across the ten conditions $+$ 80 natural), after a
pre-study audio-integrity filter removed 30 clips, mostly hard truncations, 14 of
them from \texttt{par\_llm\_F}, itself a robustness signal. Each clip receives two independent
1-5 ratings (naturalness; intelligibility), kept separate so the two judgments
	do not contaminate each other~\cite{chiang2023details}. Items are spread over 15 balanced blocks. Each
	participant rates 31 primary clips plus 1 repeated clip for intra-rater
consistency, and blocks avoid repeating a \texttt{sentence\_id}.
\emph{Part B (speaker similarity)} is a separate paired-reference section, kept
apart from Part~A to avoid mixing cognitive tasks: two clips with hidden,
randomized reference/target roles, rated 1-5 for whether they are the same
speaker. Each participant sees seven primary pairs plus one
\texttt{ground\_truth}-vs-\texttt{ground\_truth} known-answer anchor, yielding
210 primary pair ratings and 30 anchor ratings overall.

\textbf{Procedure and logging.} The Part~B known-answer anchor scored at ceiling
(SMOS 5.00), and repeat consistency was acceptable:
the mean absolute difference over the 30 repeat trials was 0.53 for naturalness and
0.30 for intelligibility. Every response logs participant, block, trial, system,
sentence, and utterance\_id.

\textbf{Analysis.} Per condition we report mean naturalness, intelligibility, and
speaker-similarity MOS (Table~\ref{tab:human}),
with \texttt{ground\_truth} as the upper anchor. Because the design is
single-stimulus and deliberately \emph{not} sentence-paired across systems, human
MOS inference is listener-paired rather than sentence-paired: for Part~A we
average each listener's non-repeat ratings within condition and apply two-sided
Wilcoxon signed-rank tests over the 30 listener-level condition means, with Holm
correction over all condition pairs per dimension. For metric validation, each human dimension is correlated with its pre-specified automatic counterparts (Table~\ref{tab:validity-cross}).
Human and automatic MOS remain independent tracks: correlation is reported, never a gate.

\section{Results and Discussion}
\label{sec:results}

\begin{table*}[t]
\caption{Objective metrics on AthenaTTS-Bench (\emph{Bench}) and the held-out set
(\emph{Held}), and subjective MOS (Part~A naturalness/intelligibility, Part~B
SMOS). Identifiers
abbreviate the released system names (\texttt{cb}=Chatterbox, \texttt{par}=Parler).
Bold marks the best TTS condition per column. \emph{LLM} SMOS is an exploratory
speaker-similarity variant of the audio-LLM judge on the deployed Part~B pairs,
weighted by human trial counts (Sec.~\ref{sec:res-judge}).}
\label{tab:systems-metrics}
\label{tab:human}
\centering
\scriptsize
\setlength{\tabcolsep}{1.1pt}
\resizebox{\textwidth}{!}{%
\begin{tabular}{@{}l*{18}{c}@{}}
\toprule
& \multicolumn{7}{c}{Objective: Bench} & \multicolumn{7}{c}{Objective: Held} & \multicolumn{3}{c}{Subjective MOS} & LLM \\
\cmidrule(lr){2-8}\cmidrule(lr){9-15}\cmidrule(lr){16-18}\cmidrule(l){19-19}
Condition & WER$\downarrow$ & CER$\downarrow$ & UTMOS$\uparrow$ & spk$\uparrow$ & judge$\uparrow$ & nat.$\uparrow$ & intel.$\uparrow$ & WER$\downarrow$ & CER$\downarrow$ & UTMOS$\uparrow$ & spk$\uparrow$ & judge$\uparrow$ & nat.$\uparrow$ & intel.$\uparrow$ & nat.$\uparrow$ & intel.$\uparrow$ & SMOS$\uparrow$ & SMOS$\uparrow$ \\
\midrule
\texttt{ground\_truth} & \NA & \NA & \NA & \NA & \NA & \NA & \NA & .053 & .017 & 3.817 & 1.000 & 4.214 & 4.105 & 4.812 & 4.21 & 4.94 & 5.00 & 5.00 \\
\texttt{cb\_base\_F} & .115 & .055 & 4.018 & .833 & 3.845 & 3.769 & 4.545 & .093 & .026 & 4.001 & .653 & 4.112 & 3.955 & 4.720 & 3.97 & \textbf{4.83} & 2.46 & 4.96 \\
\texttt{cb\_base\_M} & \textbf{.103} & \textbf{.045} & 3.700 & .786 & \textbf{3.995} & \textbf{3.935} & \textbf{4.630} & .077 & \textbf{.025} & 3.654 & .733 & 4.200 & 4.082 & \textbf{4.826} & 3.83 & 4.64 & 3.11 & 3.89 \\
\texttt{cb\_lora\_F} & .159 & .100 & \textbf{4.197} & \textbf{.872} & 3.807 & 3.782 & 4.477 & .143 & .075 & \textbf{4.188} & .711 & 3.997 & 3.890 & 4.646 & 3.17 & 4.44 & 2.86 & 5.00 \\
\texttt{cb\_lora\_M} & .121 & .059 & 3.695 & .828 & 3.918 & 3.887 & 4.541 & .100 & .033 & 3.711 & .761 & 4.173 & 4.077 & 4.800 & 4.01 & 4.52 & 3.62 & 5.00 \\
\texttt{par\_det\_F} & .250 & .204 & 3.850 & .770 & 3.568 & 3.630 & 4.126 & .123 & .078 & 3.872 & .779 & 4.167 & 4.044 & 4.777 & 3.40 & 4.72 & 4.24 & 5.00 \\
\texttt{par\_det\_M} & .211 & .160 & 3.130 & .787 & 3.674 & 3.718 & 4.214 & \textbf{.058} & .027 & 3.152 & .819 & \textbf{4.235} & \textbf{4.180} & 4.785 & \textbf{4.05} & 4.82 & 4.21 & 5.00 \\
\texttt{par\_llm\_F} & .249 & .203 & 3.820 & .766 & 3.598 & 3.650 & 4.159 & .179 & .138 & 3.844 & .746 & 4.133 & 4.115 & 4.742 & 3.35 & 4.79 & 4.28 & 5.00 \\
\texttt{par\_llm\_M} & .210 & .160 & 3.108 & .791 & 3.667 & 3.710 & 4.220 & .130 & .094 & 3.177 & .808 & 3.930 & 3.962 & 4.415 & 4.00 & 4.70 & \textbf{4.58} & 4.98 \\
\texttt{vits\_F} & .247 & .145 & 3.323 & .786 & 3.405 & 3.297 & 4.084 & .155 & .058 & 3.574 & .826 & 4.127 & 4.015 & 4.760 & 2.85 & 4.28 & 2.79 & 4.71 \\
\texttt{vits\_M} & .315 & .201 & 2.863 & .817 & 3.411 & 3.318 & 4.044 & .147 & .080 & 3.004 & \textbf{.856} & 4.058 & 3.905 & 4.737 & 3.22 & 3.94 & 3.62 & 4.75 \\
\texttt{par\_greek\_male} & .257 & .159 & 2.696 & .446 & 2.990 & 2.921 & 3.627 & \NA & \NA & \NA & \NA & \NA & \NA & \NA & \NA & \NA & \NA & \NA \\
\texttt{mms\_F} & .245 & .129 & 3.474 & .831 & 3.399 & 3.383 & 4.074 & \NA & \NA & \NA & \NA & \NA & \NA & \NA & \NA & \NA & \NA & \NA \\
\texttt{mms\_M} & .280 & .146 & 2.966 & .836 & 3.440 & 3.422 & 4.034 & \NA & \NA & \NA & \NA & \NA & \NA & \NA & \NA & \NA & \NA & \NA \\
\bottomrule
\end{tabular}}
\end{table*}

\subsection{Automatic benchmark results}
\label{sec:res-auto}
\textbf{RQ1.} Table~\ref{tab:scenarios} ranks the scenarios by pooled WER. General narration
and morphological complexity are near-solved (WER $\leq 0.12$); numbers,
punctuation, acronyms and abbreviations form a middle band (0.19-0.22); and
\emph{code-switching is in a class of its own at 0.428}, nearly twice the
next scenario, driven by Greek-trained phoneme inventories mishandling embedded
English. The phenomena a real deployment trips over are precisely the ones
general-purpose test sets omit.

\label{sec:res-policy}
\textbf{RQ2.} Aggregated over scenarios, normalization substantially reduces WER
(Table~\ref{tab:scenarios}, \emph{mean} row). Both normalizers deliver
essentially the same pooled gain, but
\emph{where} it comes from differs sharply by phenomenon (RQ3): the deterministic
rules already capture most of it, while the LLM helps mainly on the hardest,
context-dependent cases. Because reference and hypothesis are
verbalized identically before scoring (Sec.~\ref{sec:method}), this reduction
reflects genuinely better-read numbers, dates, and abbreviations rather than a
change in surface digit form.

\textbf{RQ3.} The scenario$\times$condition interaction (Table~\ref{tab:scenarios}) is the
benchmark's actionable deliverable.
\emph{Needs nothing:} \texttt{normal\_text} and \texttt{morphological} are flat
or slightly worsened by normalization, so running an 8B model there is wasted
compute.
\emph{Needs rules:} \texttt{numbers\_dates} collapses from 0.349 (raw) to
\textbf{0.087} with regex, and the LLM is actually \emph{worse} than regex
(0.145), because deterministic gender-aware expansion is exactly what rules do
well; \texttt{punctuation} is similar.
\emph{Rules, with an LLM margin:} \texttt{abbreviations} and \texttt{acronyms}
improve most with normalization and the LLM adds a further few points over
regex.
\emph{Needs context:} \texttt{codeswitching} is the only scenario where the LLM
clearly beats regex ($0.359$ vs.\ $0.450$), yet even then it remains the hardest
case: context helps but does not solve it. The judge MOS tracks this pattern
(e.g.\ \texttt{numbers\_dates} overall judge MOS rises $2.65\!\to\!3.92\!\to\!
4.02$ across raw/regex/llm), with the nuance that on numbers the LLM earns a
marginally higher MOS despite higher WER, reflecting more natural phrasings that
the error metric penalizes.

\textbf{RQ4.} Table~\ref{tab:systems-metrics} merges objective and human metrics
at the condition level. On AthenaTTS-Bench, the Chatterbox voices dominate:
\texttt{cb\_base\_M} has the lowest WER (0.103) and highest judge MOS
(3.995), while \texttt{cb\_lora\_F} reaches the highest UTMOS (4.197)
and speaker similarity (0.872). The independent fine-tune
(\texttt{par\_greek\_male}) remains weakest on UTMOS (2.696), speaker
similarity (0.446), and judge MOS (2.990), while \texttt{vits\_M}
has the highest WER (0.315). Families fail differently: Parler-TTS attains strong
naturalness but markedly higher WER ($\approx$0.21-0.25), i.e.\ a
fluency/accuracy trade-off, whereas the MMS fine-tunes are flatter without a
compensating intelligibility gain. Within every dual-voice system the female voice scores higher UTMOS than
the male, with the largest gap for \texttt{par\_det} (3.850 vs.\ 3.130),
though often at slightly higher WER. On the judge score,
\emph{53 of 66} system-voice pairs differ significantly (Wilcoxon signed-rank,
Holm-corrected $p<0.05$; Sec.~\ref{sec:method}). The 13
nonsignificant pairs are local: ten link stronger Chatterbox and Parler voices
(including same-gender \emph{det}/\emph{llm} Parler pairs), while three link the
from-scratch VITS and two MMS fine-tunes. Thus broad quality separation remains
despite ties among nearby systems. Across the 12 benchmark system-voices, the
judge's intelligibility dimension is also higher than its naturalness dimension
(4.23 vs.\ 3.59 on average).

\subsection{Human listening study}
\label{sec:res-human}

\begin{figure*}[t]
\centering
\includegraphics[width=1\textwidth]{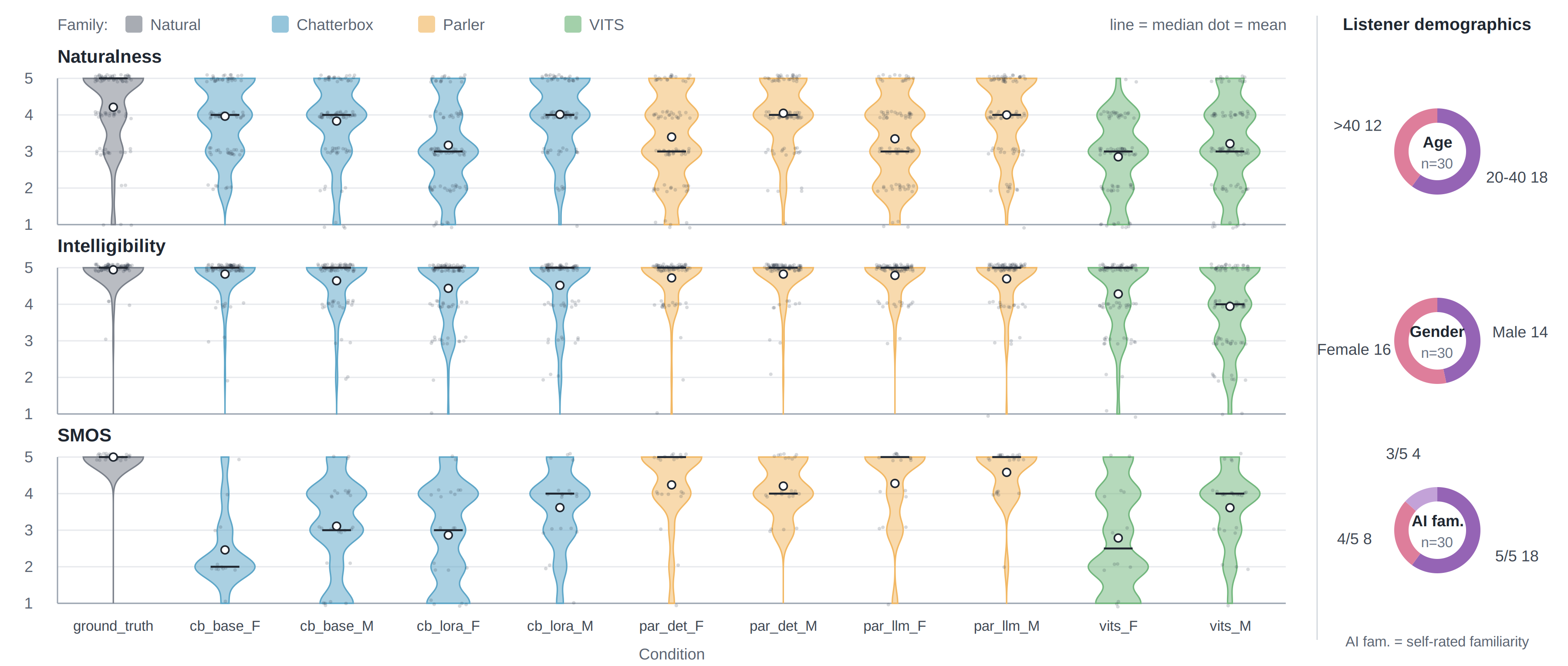}
\caption{Human MOS distributions by condition: naturalness, intelligibility, and
speaker similarity (SMOS), with median (line) and mean (dot) per condition, and
the 30-listener panel's demographics (age, gender, self-rated AI familiarity).}
\label{fig:human-violins}
\end{figure*}

Across the 30 listeners, Part~A collected 930
single-clip ratings, each scored for naturalness and intelligibility, and
Part~B added 240 speaker-similarity judgments; Figure~\ref{fig:human-violins}
shows the full per-condition rating distributions and the listener
demographics. Listeners place the natural recordings on top (naturalness 4.21,
intelligibility 4.94; Table~\ref{tab:human}); synthesized speech is near-ceiling for
subjective intelligibility (pooled TTS 4.57) but still clearly separated by
naturalness (pooled TTS 3.58), with \texttt{par\_det\_M} and
\texttt{cb\_lora\_M} most natural (4.05, 4.01) and
\texttt{vits\_F} least (2.85); Part~B speaker similarity is highest
for the Parler voices and lower for the Chatterbox and VITS voices.
Listener-paired Wilcoxon tests on Part~A condition means
confirm that naturalness separates systems more strongly than intelligibility:
after Holm correction, 24/55 naturalness pairs and 17/55 intelligibility pairs are
significant, while the natural recordings are not significantly above the two
highest-naturalness synthetic conditions. The held-out texts are also markedly
easier than AthenaTTS-Bench (clip-level means over all 560 held-out clips: WER
0.147, judge MOS 3.97), yet system rankings are stable across the two sets, so
difficulty is a property of the texts rather than a reshuffling of which systems
are strong.

\textbf{Natural-speech control.} We ran the automatic stack on the natural recordings deployed as ground-truth trials in the listening study.
On these clips the automatic metrics behave as a control should
(Table~\ref{tab:human}, \texttt{ground\_truth} row): the verbalized WER shown
there and CER (0.017) fall below
every synthetic system, while UTMOS sits above the synthetic mean. The
reference-aware audio-LLM judge, an automatic proxy rather than a human rating, rates
them among the highest-scoring conditions, with naturalness 4.11 and intelligibility 4.81.
Speaker similarity is 1.000 by construction,
since each clip is scored against itself; we report it only as a self-reference
upper-bound sanity check, not as a cross-system comparison. Audio quality control
flagged no missing clips but marked most of these recordings for possible
full-scale clipping; because these are the exact files deployed in the listening study, they were retained and scored as-is.
\subsection{Metric validity}
\label{sec:res-judge}
We validate
the automatic stack two ways: \emph{convergent} validity on AthenaTTS-Bench, where
each automatic metric is correlated against the others at the system level
($n{=}12$), and \emph{criterion} validity on the held-out set, where the automatic
metrics are correlated against listener MOS, the perceptual reference
standard, across the $n{=}10$ rated conditions.

\noindent\textbf{Convergent validity on AthenaTTS-Bench.} Treated as an
automatic proxy, the audio-LLM judge tracks the offline signals well at the
system level ($n=12$): judge MOS correlates with UTMOS at
$r=0.70$ ($p{\approx}0.01$) and, as expected, \emph{negatively} with WER at
$r=-0.83$ / $\rho=-0.88$. The dimension-specific correlations are even stronger
and semantically correct: the judge's \emph{intelligibility} dimension tracks
WER at $\rho=-0.95$, and its \emph{naturalness} dimension tracks UTMOS at
$r=0.70$.

\noindent\textbf{Criterion validity on the held-out set.}
Table~\ref{tab:validity-cross} correlates each automatic metric against the human
dimensions across the $n{=}10$ conditions, exposing what each metric captures. First,
because the held-out texts are relatively easy, human intelligibility is
ceiling-compressed (condition means
$3.9$-$4.9$), so the offline metric with the most spread, WER, tracks
human \emph{naturalness} most strongly ($\rho=-0.77$; lower WER, higher
naturalness) and human intelligibility moderately ($\rho=-0.48$): worse
systems read both less naturally and less intelligibly. Second, UTMOS, an
English-trained \emph{naturalness} predictor, does not track human naturalness
here ($\rho=-0.20$) and correlates only weakly with intelligibility
($\rho=0.28$); we therefore retain it only for relative comparison. Third, the
reference-aware judge is the only \emph{non-error} signal positively associated
with both dimensions ($\rho=0.44$ naturalness, $0.32$ intelligibility), though
less strongly than WER. Part~B speaker similarity adds a fourth
pairing: human SMOS tracks the ECAPA cosine only moderately ($\rho=0.30$,
Pearson~$0.51$; $n=10$), consistent with ECAPA being a relative voice-preservation
signal rather than a perceptual identity score. An exploratory speaker-similarity
variant of the audio-LLM judge, scored on all 112 deployed Part~B pairs, saturates
near the top of the scale (mean 4.83 weighted by human trial counts, vs.\ human
3.81; seven of ten conditions ${\geq}4.9$), so despite a moderate rank correlation
($\rho=0.50$) we do not count it as validity evidence: speaker-similarity judging
with audio-LLMs still needs dedicated prompt and task design. We read these numbers cautiously
(ten conditions, on the easier held-out set), but they reinforce the use of
multiple signals and caution against leaning on UTMOS cross-lingually.

\begin{table}[t]
\caption{Spearman $\rho$ between automatic metrics and human MOS across
$n{=}10$ conditions.}
\label{tab:validity-cross}
\centering
\footnotesize
\setlength{\tabcolsep}{4pt}
\begin{tabular}{@{}lccc@{}}
\toprule
Automatic metric & human nat. & human intel. & human SMOS \\
\midrule
WER ($\downarrow$)           & \textbf{\textminus0.77} & \textbf{\textminus0.48} & --- \\
UTMOS ($\uparrow$)           & \textminus0.20 & 0.28 & --- \\
ECAPA spk-sim ($\uparrow$)   & --- & --- & \textbf{0.30} \\
judge MOS ($\uparrow$)       & 0.44 & 0.32 & 0.50 \\
\bottomrule
\end{tabular}
\end{table}

\subsection{Conclusion and future work}
\label{sec:limitations}
\label{sec:conclusion}
AthenaTTS-Bench pairs a phenomenon-stratified Greek TTS test set with a
normalization-fair WER/CER protocol, a triangulated evaluation stack, and a
held-out listener study for metric validation, showing that normalization
substantially reduces WER, that Greek text phenomena sort into a
needs-nothing/needs-rules/needs-context taxonomy with code-switching the
dominant unsolved difficulty, and that model families fail in distinct ways
(e.g., the Parler fluency-accuracy trade-off).

Several caveats bound these conclusions. WER measures intelligibility
\emph{through} an ASR model and inherits its Greek errors, so we triangulate
rather than treat it as ground truth. UTMOS is trained mainly on English MOS data,
so we retain it only as a relative signal. Pretrained-language coverage limits both TTS systems and audio-LLM judges in under-served languages: models may be weaker because the language is underrepresented in their pretraining, and judge
calibration may not transfer from high-resource languages. The audio-LLM judge is
also a cloud model with its own preferences, the one component of the stack that
is \emph{not} offline, so we report it as a validated proxy and release its prompt and raw outputs rather than as a stand-in for listeners. The texts are
Wikipedia-register, so expressive style is assessed for plausibility, not emotion
accuracy. The human listening study (Sec.~\ref{sec:human}, Table~\ref{tab:human})
is smaller than the automatic benchmark and uses the easier held-out set, so it
validates metric behavior rather than replacing the phenomenon-stratified
evaluation.
The scenario schema, normalization conditions, and validation protocol
are language-agnostic; only the rule grammar and prompts are
Greek-specific. We are porting the framework to further under-resourced
languages. The benchmark, evaluation code, prompts, and per-clip outputs
are available at
\url{https://github.com/athena-ilsp/athena-tts-bench};
proprietary training corpora are excluded. Future work extends listening
tests to harder phenomena and investigates judge prompts and offline
audio-LLM alternatives.

\section*{Acknowledgments}
This work received partial funding from the European High-Performance
Computing Joint Undertaking (JU) under Grant
Agreement No. 101234269 for the Pharos AI Factory project,
as well as from the Greek Ministry of Digital Governance
and Artificial Intelligence. We acknowledge the EuroHPC Joint Undertaking for awarding this project access to the
EuroHPC supercomputer LEONARDO, hosted by CINECA
(Italy) and the LEONARDO consortium through a EuroHPC
Development Access call (Project No. EUHPC-D29-081).

\section*{AI-Generated Content Disclosure}
The authors used a large language model (Claude Opus 5) to assist with language
editing. All technical content and experimental results are based
on the authors' work.

\bibliographystyle{IEEEtran}
\bibliography{bibliography}

\end{document}